\documentclass[letterpaper]{article} %
\usepackage[ccby]{aaai2027}  %
\usepackage[hyphens]{url}  %
\usepackage{graphicx} %
\usepackage{natbib}  %
\usepackage{caption} %
\usepackage{algorithm}
\usepackage{algorithmic}
\usepackage{booktabs}

\usepackage{tikz}
\usetikzlibrary{arrows.meta}

\copyrighttext{Extended version of the paper published in Proc.\ of AAAI-27. Copyright \copyright\space 2027, AAAI (www.aaai.org), under the \mbox{CC~BY~4.0} license: https://creativecommons.org/licenses/by/4.0/.}

\title{Encoding Best-First Search for Temporal Planning into Reinforcement Learning\\(Extended Version)}

\author{
    Irene Brugnara\thanks{Corresponding Author. Email: ibrugnara@fbk.eu.},
    Andrea Micheli
}
\affiliations{
    Fondazione Bruno Kessler, Trento, Italy
}

\usepackage{xspace}
\usepackage{amsmath}
\usepackage{amsthm}
\usepackage{amssymb}
\usepackage{amsfonts}

\newcommand{\tuple}[1]{\langle #1 \rangle}
\newcommand{\eqbydef}{\: \dot{=} \:}
\DeclareMathOperator*{\argmax}{arg\,max}
\DeclareMathOperator*{\argmin}{arg\,min}

\newtheorem{definition}{Definition}
\newtheorem{proposition}{Proposition}
\newtheorem{theorem}{Theorem}
\newcommand{\deftitle}[1]{\textbf{#1}\xspace}

\newcommand{\trainingset}{\mathcal{P}_\mathcal{D}^k\xspace}
\newcommand{\problemset}{\mathbb{P}_\mathcal{D}^k\xspace}
\newcommand{\problem}{\mathcal{P}\xspace}
\newcommand{\domain}{\mathcal{D}\xspace}
\newcommand{\domainproblem}{\tuple{\domain, \problem}}

\newcommand{\statespace}{\ensuremath{\mathcal{S}_{\domainproblem}}\xspace}
\newcommand{\successors}[1]{N(#1)}
\newcommand{\goals}{\mathcal{G}_{\domainproblem}}
\newcommand{\initialstate}{\mathcal{I}_{\domainproblem}}

\newcommand{\augstatespace}{\ensuremath{\tilde{\mathcal{S}}_{\domainproblem}}\xspace}
\newcommand{\augsuccessors}[1]{\tilde{N}(#1)\xspace}
\newcommand{\auggoals}{\tilde{\mathcal{G}}_{\domainproblem}\xspace}
\newcommand{\auginitialstate}{\tilde{\mathcal{I}}_{\domainproblem}}
\newcommand{\aughstar}{\tilde{h}^*}
\newcommand{\augsigma}{\tilde{\sigma}}

\newcommand{\terminal}{\dag}
\newcommand{\appl}[1]{\Psi(#1)}     %

\newcommand{\dataset}{\Tilde{\mathcal{P}}^k_{\mathcal{D}}}
\newcommand{\tamer}{\textsc{Tamer}\xspace}
\newcommand{\majsp}{\ensuremath{\textsc{MAJSP}}\xspace}
\newcommand{\replenish}{\textsc{Replenish}\xspace}
\newcommand{\kitting}{\textsc{Kitting}\xspace}

\newcommand{\myparagraph}[1]{\vskip 4pt \noindent \textbf{#1. }}

\begin{document}
\maketitle

\begin{abstract}
Recent works tackled the problem of learning domain-specific heuristics for
automated temporal planning using reinforcement learning. The core idea is to
learn a value function on an MDP defined on a set of training instances, and
then convert the value function into a planning heuristic for instances drawn
from the same distribution of problems.

In this paper, we formulate a novel MDP on the training instances to closely
capture, at learning time, the behavior of a queue-based search approach. An MDP
state is the search frontier, that is an arbitrary-sized set of states possibly
at different depths, and we learn a policy, i.e. a probability distribution over
the frontier, instead of a value function. We prove that the optimal policy of
this MDP expands states in the order induced by the optimal distance heuristic,
and we parametrize the policy so that a ranking function can be then directly
extracted and used in a standard GBFS schema. We experimented on a selection of
temporally expressive planning domains, showing that our approach learns
better guidance in less time in absence of symbolic heuristics.
\end{abstract}

\section{Introduction}

Automated temporal planning is the problem of synthesizing a course of action
to achieve a desired goal condition, given a formal description of a timed
system. It captures many application domains, such as robotics, logistics and
process automation, where time is a first-class citizen, but scalability
remains the key issue for temporal planners. Using machine learning to specialize a planner for a domain and
distribution of problems is a promising way to mitigate this issue.

A recent line of work tackles this specialization by means of Reinforcement
Learning (RL): a set of training instances is encoded as a suitably designed
Markov Decision Process (MDP), an estimate of its optimal value function is
learned and transformed into a heuristic guiding a search-based planner on
unseen instances drawn from the same distribution
\cite{aaai21,brugnara_ecai_2025}; a similar schema has also been explored for
classical planning \cite{rl-classical}. In all these approaches, the MDP mirrors
the execution of the plan: an episode is a single walk in the search space,
where each action is the choice of one successor of the current state. Learning
thus happens on a hill-climbing-like process, while the learned guidance is
eventually deployed inside a queue-based search algorithm such as Greedy
Best-First Search (GBFS), which maintains a frontier of candidate states,
possibly at different depths, and can backtrack. This mismatch is a source of
sub-optimality: the value function is trained to compare the children of a
single state, but at planning time it must rank arbitrary states across the
whole frontier.

In this paper, we close this gap with a novel MDP over the training instances
that directly captures, at learning time, the behavior of a queue-based search:
an MDP state is the current search frontier, i.e. an arbitrary-sized set of
planning states possibly at different depths of the search tree; an action is
the selection of the frontier state to expand next, and a transition replaces
it with its successors, exactly as in best-first search. The optimal policy of
this MDP minimizes the number of expanded states, and coincides with the
expansion order induced by the optimal distance heuristic. Instead of learning a
value function, we learn a policy, i.e. a probability distribution over the
frontier; crucially, we parametrize it so that a ranking function over
individual search states can be directly extracted and plugged, unchanged, into
a standard GBFS schema. Since
GBFS only depends on the order its guidance induces, such a ranking is a
weaker, and thus potentially easier, target than distance estimation, and we
show that our policy class, thanks to a learnable frontier-aware softmax
inverse temperature, is expressive enough to realize any target ranking as an almost
deterministic policy. A further benefit is that episodes simulate a complete
search rather than a single greedy walk: the agent can recover from mistakes by
backtracking, so episodes reach a goal far more often, providing informative
reward from the start of training; moreover, learning is \emph{anytime}, as
it can be stopped at any point and the current ranking deployed. Despite an MDP
state being an entire frontier, both learning rollout and planning cost one network
evaluation per generated state, the same accounting as any other heuristic.

We experimentally evaluate our approach on a selection of temporally expressive planning domains
against the value-function-based schema of previous work, showing that it
learns quicker and yields better guidance when no symbolic heuristic is
available.

\section{Related Work}
\label{sec:related}

Combining automated planning and Machine Learning (ML) is an active research
area, but almost all the literature targets classical planning: ML has
been used to learn planning models \cite{model_learning,geffner_model_learning},
generalized policies \cite{asnets,geffner-gnn,rossetti_icsps24}, plan cost
estimates \cite{scala_plan_cost} and combinations of symbolic heuristics
\cite{combine_heuristics}. In temporal planning, we are only aware of
\citet{aaai21} and \citet{brugnara_ecai_2025}, which we use as baselines, of
\citet{buffet2009factored}, who learn a factored policy with policy-gradient RL
for concurrent probabilistic problems, and of \citet{macro_events}, who
automatically select macro-events for heuristic-search temporal planning.
Many works learn classical planning heuristics from databases of plans or
search spaces, using case-based reasoning
\cite{case-based-learning-heuristics}, control rules \cite{fern-ck},
bootstrapping \cite{learn_heuristics}, neural networks
\cite{malte_learning,dillon_aaai24} and classical ML models
\cite{dillon_icaps24}. Unlike these supervised approaches, we require no plans as
input and we target temporal planning with intermediate conditions and effects.

Closer to us, some works learn a ranking function instead of a distance
estimate. \citet{Chrestien23} propose loss functions for optimizing ranking functions and show
that a ranking suffices for strictly optimal search efficiency, but they only
compare the states on an optimal path with the open list of a search expanding
optimal-path nodes exclusively, whereas we compare nodes in the frontier of a generic
search. \citet{hao2024guiding} learn a ranking by pairwise
classification to guide GBFS, training only on the states of a solution plan and
their siblings, while at planning time it must order a queue of states that can
be far apart in the search space, a significant generalization challenge. \citet{rank-learn} learn a state ranking function for a
multi-queue planner. All these works are supervised, whereas our learning is
fully automatic.

\citet{geffner-gnn} learn general policies as state transition classifiers with
actor-critic RL: they can only compare sibling states, as they select a successor of the current state, whereas the support of our policy is
the whole frontier. \citet{Bhardwaj17} formulate an MDP similar to ours, whose policy
decides which node to expand next, for robotic motion planning under uncertainty; like us they minimize the search effort instead of
estimating a cost-to-go, but learn by imitating a clairvoyant oracle.

Finally, \citet{orseau2018} introduce LevinTS, a policy-guided search algorithm; the policy is a distribution over the frontier obtained from a learned policy over actions. \citet{orseau2021} combine LevinTS with $A^*$ in Policy-guided Heuristic Search; they train the frontier policy with the Bootstrap process of \citet{learn_heuristics} and not with RL. \citet{rl-classical} use symbolic
heuristics as dense reward generators to improve the sample efficiency of RL for
classical planning; as in previous temporal planning work, their MDP models a
single walk in the search space.

\section{Problem Definition}

We borrow the problem setup of previous work \cite{aaai21,brugnara_ecai_2025} and we use
ANML \cite{anml} to specify action-based temporal planning problems: the
language allows durative actions (similarly to PDDL 2.1 \cite{pddl21}) and
``Intermediate Conditions and Effects'', that is, conditions checked and effects
applied at arbitrary points in time during action execution; \citet{tamer} give
the details of the language and of its semantics. As customary in
planning, a \deftitle{planning
instance} is a pair $\domainproblem$ of a ``domain'' $\domain$, containing the
set of predicates and action schemata, and a ``problem'' $\problem \eqbydef
\tuple{\mathcal{O}, \mathcal{I}, \mathcal{G}}$, where $\mathcal{O}$ is a finite
set of objects to instantiate the domain elements and $\mathcal{I}$ and
$\mathcal{G}$ are sets of ground atoms over the predicates of $\domain$
representing the initial state and the goal. Semantically, we first ground the
instance, getting rid of action parameters by substituting all the possible
combinations of objects; a valid plan is then a simulation of the system from the
initial state to a goal state.

Given a ground planning instance, planners such as POPF \cite{popf} or
\tamer \cite{tamer} search an interleaving of \emph{events} (also
called happenings, time-points or snap-actions) that represent the discrete
changes of state in a plan: the abstract sequence of events can be
concretized to a valid plan by scheduling the temporal constraints, which are
collected during the search in a Simple Temporal Network (STN) \cite{stn}.
Search states record the true ground predicates, the active durative conditions
to be maintained, the agenda of future commitments to be resolved and the STN;
their formal definition is given by \citet{brugnara_ecai_2025}.
We indicate the (infinite) set of possible search states for a given instance
$\domainproblem$ as \statespace, with $\initialstate \in \statespace$ its
initial search state and $\goals \subseteq \statespace$ its set of goal states.
Given a state $\sigma \in \statespace$, we write $\successors{\sigma}$ for the
set of successors of $\sigma$, i.e., the states obtained by applying an event
applicable in $\sigma$. Following
\citet{brugnara_ecai_2025}, we consider a tree-shaped search space rooted at
$\initialstate$, because most planners do not perform state merging as it is
computationally heavy for temporal planning in general
\cite{temporal-subsumption}.

We assume that a bound $k$ on the number of objects for both training and
testing problems is known, since it is needed to construct the size of the
first layer of the feed-forward neural network that we will learn; the
\deftitle{set of $k$-bounded planning problems} for a domain $\domain$ is
$\problemset \eqbydef \{ \tuple{\mathcal{O}, \mathcal{I}, \mathcal{G}} \mid k
\geq |\mathcal{O}| \}$. We are interested in a particular subset $\dataset
\subseteq \problemset$, we assume a uniform distribution over it, and we assume
to have a sample of this distribution available as a subset $\trainingset
\subseteq \dataset$, which will be our training set.

Our aim is to synthesize guidance for a queue-based search planner, in
particular for the Greedy Best-First Search (GBFS) schema: the planner
maintains a priority queue of open search states (the \emph{frontier}),
initialized with the initial state; at each iteration, it extracts the most
promising state from the queue and \emph{expands} it, inserting its
successors in the queue, until a goal state is generated. In this schema, the
only decision point is which state to extract from the queue, and the queue is
ordered according to a function of the individual states, which we call a
ranking function.

\begin{definition} \label{def:ranking}
  A \deftitle{ranking function} for a training set $\trainingset$ is a
  function $r : \left( \bigcup_{\problem \in \problemset} \statespace \right)
  \times \problemset \rightarrow \mathbb{R} \cup \{-\infty\}$, taking the value
  $-\infty$ only on dead ends, i.e. states from which no goal state is
  reachable. A GBFS planner guided by $r$
  always expands a state $\sigma \in \argmax_{\sigma' \in F}
  r(\tuple{\sigma', \problem})$, where $F$ is the current frontier.
\end{definition}

Similarly to a heuristic, a ranking function takes in input a search state and
the description of the problem being solved, so that a single function can be
applied across different instances of the same domain. Differently from a
heuristic, however, a ranking function is not required to estimate the distance
from a state to the goal: since GBFS is only sensitive to the \emph{order} its
guidance induces on the frontier, the actual values of $r$ are irrelevant as
long as the induced order is good, and any strictly decreasing transformation
of a heuristic (e.g. its negation) yields exactly the same GBFS behavior as the
heuristic itself. In this sense, learning a ranking function is a weaker (and
thus potentially easier) learning target than the distance estimation target of
previous work \cite{aaai21,brugnara_ecai_2025}: we do not need to regress the value of the
optimal distance heuristic, but only to reproduce the expansion order it
induces. Our aim is then to automatically learn from $\trainingset$ a ranking
function $r$ that minimizes the number of states expanded by a GBFS planner
guided by $r$, with the overall idea that the learned ranking will generalize
to problems ``similar'' to the ones in $\trainingset$, i.e. problems in
$\dataset \setminus \trainingset$.

\section{MDP Formulation}

We now encode a whole training set of planning problems as a single Markov
Decision Process (MDP) whose policy mimics a queue-based search. Since
the MDP mixes search states coming from different planning instances, we first
introduce an auxiliary notation that pairs a search state with the problem it
belongs to. Given a problem $\problem \in \problemset$, we let
$\augstatespace \eqbydef \{ \tuple{\sigma,\problem} \mid \sigma \in \statespace \}$
be the set of its search states augmented with the problem itself, and we lift
the successor, goal and initial-state notions accordingly:
\[ \augsuccessors{\tuple{\sigma,\problem}} \eqbydef \{ \tuple{\sigma',\problem} \mid \sigma' \in \successors{\sigma} \}, \]
\[ \auggoals \eqbydef \{ \tuple{\sigma,\problem} \mid \sigma \in \goals \}, \qquad
   \auginitialstate \eqbydef \tuple{\initialstate, \problem}. \]
We write $\augsigma$ for a generic augmented state $\tuple{\sigma,\problem}$.

The optimality target of the search is captured by the optimal distance
heuristic, which measures the minimum number of events separating a state from
a goal of its own instance.

\begin{definition}
  The \deftitle{optimal distance heuristic} is the function
  $ \aughstar : \bigcup_{\problem \in \problemset} \augstatespace \rightarrow \mathbb{R} \cup \{+\infty\} $
  such that, for each $\problem \in \problemset$ and each
  $\augsigma \in \augstatespace$, $\aughstar(\augsigma)$ is the minimum
  $d$ such that there exists a sequence
  $\tuple{\augsigma_0, \augsigma_1, \ldots, \augsigma_d}$ with
  $\augsigma_0 = \augsigma$, $\augsigma_d \in \auggoals$ and
  $\augsigma_j \in \augsuccessors{\augsigma_{j-1}}$ for all
  $j \in \{1, \ldots, d\}$ (and $+\infty$ if no such sequence exists).
\end{definition}

\myparagraph{The MDP} Given a training set $\trainingset$, its MDP encoding is
the tuple $\tuple{S, A, \appl{\cdot}, T, R, \rho, \gamma}$ defined as follows.
\begin{itemize}
    \item The state space is $S \eqbydef \{ \terminal \} \cup \bigcup_{\problem \in \trainingset} 2^{\augstatespace}$, where $\terminal$ is a fresh symbol denoting the terminal state: a non-terminal MDP state is a \emph{set} of augmented search states, i.e. a search frontier, all belonging to the same instance.
    \item The action space is $A \eqbydef \bigcup_{\problem \in \trainingset} \augstatespace$: an action is the choice of one augmented state to expand.
    \item The set of applicable actions is the frontier itself, $\appl{s} \eqbydef s$ for all $s \in S \setminus \{ \terminal \}$: any state in the frontier can be expanded.
    \item The transition function is deterministic; for all $s \in S \setminus \{ \terminal \}$ and $a \in \appl{s}$,
        \[ T(s, a) \eqbydef
        \begin{cases}
            \terminal & \mbox{if } \augsuccessors{a} \cap \auggoals \not = \emptyset\\
            \left( s \setminus \{a\} \right) \cup \augsuccessors{a} & \mbox{otherwise.}
        \end{cases} \]
        Hence, when we expand a state and we encounter a goal state among its successors, we end the episode. Instead, expanding any other state replaces it in the frontier with its successors.
    \item The initial-state distribution selects one instance uniformly at random and starts from its (singleton) frontier: for all $s \in S \setminus \{ \terminal \}$,
        \[ \rho(s) \eqbydef
        \begin{cases}
            \frac{1}{|\trainingset|} & \mbox{if } s = \{ \auginitialstate \} \mbox{ for some } \problem \in \trainingset \\
            0 & \mbox{otherwise.}
        \end{cases}
        \]
    \item The reward $R$ and discount $\gamma$ encode the objective of minimizing the number of expansions:\footnote{Other reward schemata are possible (e.g. a constant $-1$ per expansion with $\gamma = 1$) and induce the same optimal policy; we adopt the binary one throughout this paper.}
        \[ R(s,a,s') \eqbydef \begin{cases} 1 & \mbox{if } s' = \terminal \\ 0 & \mbox{otherwise,} \end{cases} \qquad 0 < \gamma < 1. \]
\end{itemize}

An MDP state is the current frontier of a
best-first search: a set of planning states, possibly at different depths of
the search tree. A transition corresponds to a single \emph{expansion}: the
policy picks the most promising state, which is removed from the frontier and
replaced by its successors, exactly as in the GBFS schema of the previous
section. An applicable action is thus the choice of which frontier state to
extract next. The initial-state distribution reflects a uniform choice of the
training instance to solve, after which the MDP dynamics simulate the search
on that instance. Since one MDP step is one expansion, the length of an
episode equals the number of expanded states, and the reward makes the optimal
policy the one minimizing this number: the single unit of reward is discounted
once per expansion, so reaching a goal earlier is worth more.
Previous work \cite{aaai21,brugnara_ecai_2025} aimed at transforming
the value function into a heuristic, instead we do not learn the value function
at all: we learn the policy directly.

We assume all instances in
$\trainingset$ are solvable; hence a reachable frontier can never become
empty, i.e. $\appl{s} \neq \varnothing$ for every $s \neq \terminal$ reachable
from the support of $\rho$. The state space $S$ is infinite, because the
planning search space is infinite, yet every reachable state $s$ is a
\emph{finite} set (the frontier grows by a bounded branching factor at each
step), so the policy always ranges over finitely many actions. The MDP is not
guaranteed to terminate: a policy may keep expanding states along an infinite
branch without ever generating a goal. In practice we handle this by
truncating episodes after a fixed budget of expansions (just like in a GBFS algorithm we can set a limit on the number of expanded states).

An MDP state is simply
the current frontier: it records the open states still to be expanded but,
crucially, no \emph{closed set} of already-expanded states. Omitting the closed set means the search performs no loop prevention by state merging. This is
sound precisely because, as recalled in the previous section, temporal planners
explore a \emph{tree} rooted at $\initialstate$: they do not merge states, since
detecting that two search states are equivalent is computationally heavy for
temporal planning in general \cite{temporal-subsumption}. In classical or
numeric planning, where the search space is a graph and revisiting states is
common, a closed set would be needed to avoid expanding the same state twice. Our
formulation is therefore specific to the tree-shaped search of temporal
planning.

\myparagraph{Optimal policy} Let $\pi^*$ be a deterministic optimal policy of
the MDP. Its behavior is characterized by the following proposition.

\begin{proposition} \label{prop:optimal-policy}
  For every reachable frontier $s \in S \setminus \{ \terminal \}$,
  \[ \pi^*(s) \in \argmin_{\augsigma \in s} \aughstar(\augsigma). \]
\end{proposition}

\noindent \emph{Proof sketch.} The return of an episode of length $L$ is
$\gamma^{L-1}$, which is strictly decreasing in $L$ because $0 < \gamma < 1$,
so maximizing the return is
equivalent to reaching $\terminal$ in the fewest transitions. From a frontier
$s$, the shortest expansion sequence that generates a goal has length
$\min_{\augsigma \in s} \aughstar(\augsigma)$, because expanding a state
$\augsigma$ exposes at least one successor with distance
$\aughstar(\augsigma) - 1$, and no expansion can decrease the frontier's
minimum distance by more than one. Repeatedly extracting a state of minimal
$\aughstar$ therefore drives this minimum to zero in the least number of
steps, and any other choice can only delay termination. $\square$

\noindent A direct consequence is that following $\pi^*$ from the initial
frontier $\{\auginitialstate\}$ expands exactly $\aughstar(\auginitialstate)$
states, and the sequence of extracted states is a minimum-length plan (in
number of events) for $\problem$. This is precisely the expansion order that a
GBFS planner ordered by increasing $\aughstar$ would follow: recovering
this order is the learning target, and the ranking function of
Definition~\ref{def:ranking} is the object that reproduces it.

This encoding departs from
the walk-based MDP of previous work \cite{aaai21,brugnara_ecai_2025} in two ways that matter
in practice. First, because a state is the whole frontier, the policy compares
\emph{arbitrary} sets of search states across different depths, not only the
siblings of a single node; this is exactly the comparison a queue-based
planner performs at deployment, closing the train/test mismatch. Second, since
an episode simulates a complete search rather than a single greedy walk, the
agent can recover from a bad expansion (e.g. a dead-end state) by extracting another frontier state,
so episodes reach a goal far more often and provide informative reward from
the start of training. A further practical benefit is that the truncation
horizon now has the clean semantics of an \emph{expansion budget}, rather than
an estimate of the expected plan length as in the walk-based encoding, which
is why we can afford a comparatively large horizon.

\subsection{The Algorithm}

We learn the policy of the MDP directly with the REINFORCE policy-gradient
algorithm \cite{williams1992}, parametrizing it so that a ranking function
over individual search states (Definition~\ref{def:ranking}) can be read off the learned
policy and plugged, unchanged, into the GBFS schema of the previous section.

\myparagraph{Policy parametrization} A parametrized ranking function takes as input a single augmented state $\augsigma$ and outputs a scalar $r_\theta(\augsigma) \in \mathbb{R}$, where $\theta$ are the learnable parameters.
The
policy is the softmax over the frontier induced by these ranks:
\begin{equation} \label{eq:policy}
  \pi_\theta(\augsigma \mid s) \eqbydef
  \frac{\exp\!\left(\beta(s)\, r_\theta(\augsigma)\right)}
       {\sum_{\augsigma' \in s} \exp\!\left(\beta(s)\, r_\theta(\augsigma')\right)}
  \qquad \augsigma \in s,
\end{equation}
where $\beta > 0$ is the inverse temperature of the softmax. The most
probable action is the state of \emph{maximum} rank, hence
$\argmax_{\augsigma \in s} \pi_\theta(\augsigma \mid s) =
\argmax_{\augsigma \in s} r_\theta(\augsigma)$: the greedy action of the
learned policy coincides with the state a GBFS planner would expand when
ordered by decreasing $r_\theta$. Crucially, $r_\theta$ scores each state independently,
so once trained it \emph{is} a ranking function in the sense of
Definition~\ref{def:ranking} and can be used as the queue key of a standard GBFS,
without looking at the other states in the queue. As
Proposition~\ref{prop:optimal-policy} shows, the optimal such ranking reproduces the
expansion order of $\aughstar$.

We consider a learnable, frontier-aware inverse temperature
\begin{equation} \label{eq:beta}
  \beta(s) \eqbydef \frac{1}{\Delta} \log\!\big(\max(|s| - 1,\, 1) \cdot c_{\epsilon} \big),
\end{equation}
where $c_{\epsilon}$ is a learnable scalar and $\Delta > 0$ a rank gap; the clipping handles the trivial case of singleton frontiers, for which the choice of action is immaterial anyway. The presence of the state cardinality  $|s|$ counteracts
the natural flattening of the softmax as the frontier grows, keeping the
sharpness of the policy roughly stable across frontier sizes, while
$c_{\epsilon}$ lets the agent tune the overall exploration/exploitation balance.

A policy parametrized by \eqref{eq:policy} and \eqref{eq:beta} is able to approximate the optimal policy of the MDP up to arbitrary precision, and this is formalized by the following theorem.

\begin{theorem} \label{thm:sharp}
Let $r$ be an arbitrary perfectly ordered ranking function (Definition~\ref{def:ranking}), i.e. one such that $r(\augsigma)<r(\augsigma') $ if $\aughstar(\augsigma) > \aughstar(\augsigma')$. Assume there exists $\Delta > 0$ such that any two distinct ranks differ by at least $\Delta$. Then for each $\epsilon \in \left(0, \frac{1}{2}\right)$, and for each reachable state $s \in S$ s.t. $|s|>1$, the policy \eqref{eq:policy} induced by $r$, with $\beta$ given by \eqref{eq:beta} and $c_{\epsilon} = \frac{1-\epsilon}{\epsilon}$, is $\epsilon$-deterministic around the set of maximum-rank states $\tilde{\Sigma}^\star_s = \argmax_{\augsigma \in s} r(\augsigma)$, which all have minimum optimal heuristic in $s$:
\begin{equation}
    \pi(\tilde{\Sigma}^\star_s \mid s) \eqbydef \sum_{\augsigma \in \tilde{\Sigma}^\star_s} \pi(\augsigma \mid s) \geq 1 - \epsilon.
\end{equation}
\end{theorem}

\noindent \emph{Proof sketch.}
Write $r^\star = \max_{\augsigma \in s} r(\augsigma)$, $k = |\tilde{\Sigma}^\star_s| \geq 1$ and $\beta = \beta(s)$. Since
$\epsilon < 1/2$ we have $c_\epsilon > 1$, hence $(|s|-1) c_\epsilon > 1$
for $|s| > 1$ and $\beta > 0$ by \eqref{eq:beta}. Since $r^\star \geq r(\augsigma) + \Delta$ for all $\augsigma \in s \setminus \tilde{\Sigma}^\star_s$, and $\beta > 0$,
\[ \begin{aligned}
   \pi(\tilde{\Sigma}^\star_s \mid s)
   &= \frac{k\exp(\beta r^\star)}
       {k\exp(\beta r^\star) + \sum_{\augsigma' \notin \tilde{\Sigma}^\star_s} \exp(\beta r(\augsigma'))}\\
   &\geq \frac{k}{k+(|s|-k) \exp(-\beta \Delta)}\\
  &\geq \frac{1}{1+(|s|-1) \exp(-\beta \Delta)} = 1 - \epsilon,
\end{aligned} \]
where the second inequality holds since $k \geq 1$, and the last equality follows from $\exp(-\beta \Delta) = \big((|s|-1)
c_\epsilon\big)^{-1}$ and $1/c_\epsilon = \epsilon / (1-\epsilon)$. $\square$

Intuitively, Theorem \ref{thm:sharp} says that the learnable inverse temperature \eqref{eq:beta}  makes the policy class
expressive enough to realize \emph{any} target ranking as an almost
deterministic policy.

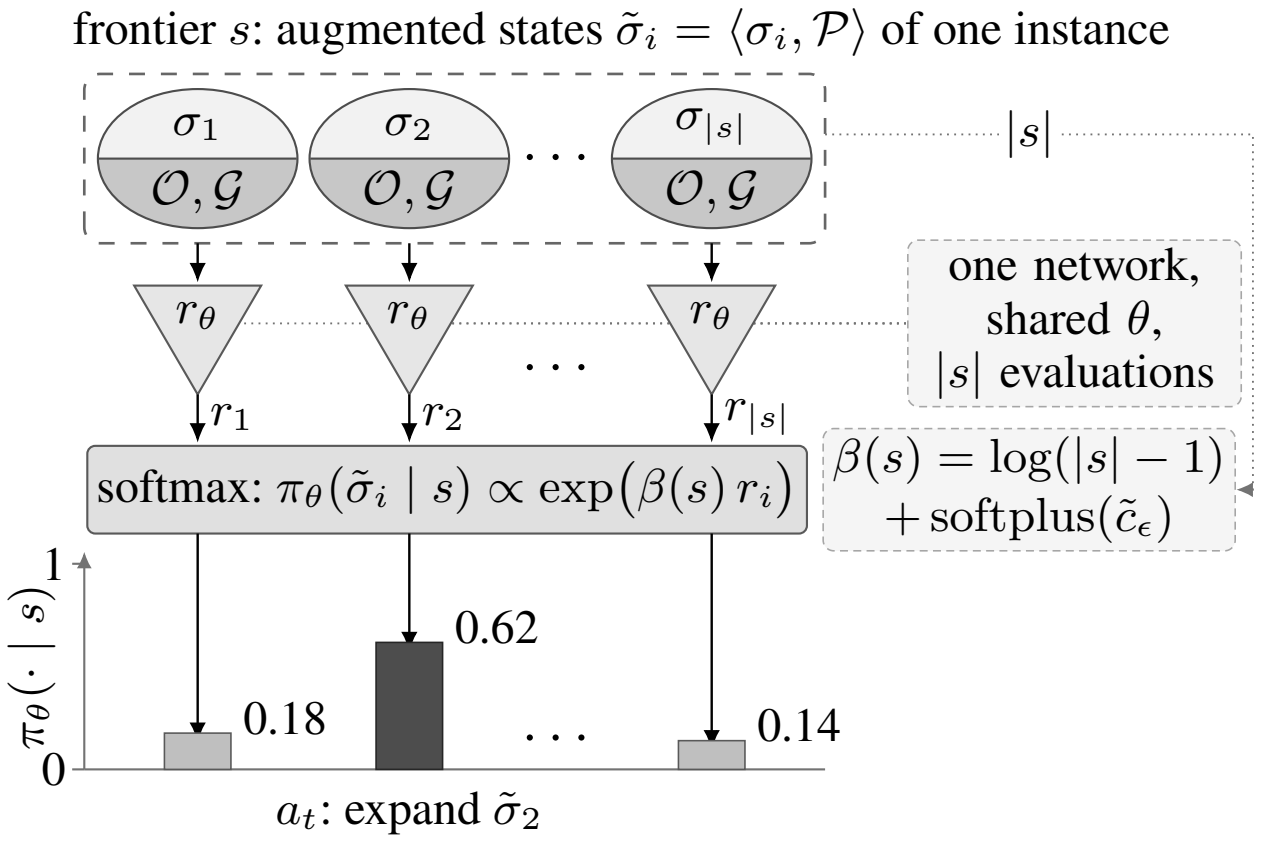
\begin{figure}[tb]
\centering
\begin{tikzpicture}[
  x=1cm, y=1cm, font=\small,
  ovL/.style={fill=black!5},
  ovR/.style={fill=black!22},
  ovD/.style={draw=black!70, line width=0.4pt},
  frontier/.style={draw=black!60, dashed, line width=0.5pt, rounded corners=3pt},
  tri/.style={fill=black!10, draw=black!65, line width=0.4pt},
  smx/.style={fill=black!12, draw=black!65, line width=0.4pt,
              rounded corners=1.5pt},
  bar/.style={fill=black!25, draw=black!65, line width=0.3pt},
  barwin/.style={fill=black!70, draw=black!85, line width=0.3pt},
  side/.style={draw=black!35, dash pattern=on 1.5pt off 1pt, line width=0.3pt,
               rounded corners=2pt, align=center, text width=2.10cm, inner sep=1.5pt},
  axis/.style={draw=black!55, line width=0.4pt},
  flow/.style={-{Latex[length=1.3mm,width=1.1mm]}, line width=0.45pt},
  tether/.style={densely dotted, draw=black!55, line width=0.35pt},
  tap/.style={densely dotted, draw=black!55, line width=0.35pt,
              -{Latex[length=1.1mm,width=1mm]}},
]

\node[anchor=west] at (0.45,0.98)
  {frontier $s$: augmented states $\augsigma_i = \tuple{\sigma_i,\problem}$ of one instance};
\draw[frontier] (0.65,-0.42) rectangle (5.55,0.70);

\foreach \cx/\lab in {1.4/{\sigma_1}, 2.8/{\sigma_2}, 4.8/{\sigma_{|s|}}} {
  \begin{scope}[shift={(\cx,0.14)}]
    \fill[ovL] (-0.66,0) arc[start angle=180, end angle=0,
      x radius=0.66, y radius=0.46] -- cycle;
    \fill[ovR] (-0.66,0) arc[start angle=180, end angle=360,
      x radius=0.66, y radius=0.46] -- cycle;
    \draw[ovD] (0,0) ellipse[x radius=0.66, y radius=0.46];
    \draw[ovD] (-0.655,0) -- (0.655,0);
    \node at (0, 0.21) {$\lab$};
    \node at (0,-0.22) {$\mathcal{O},\mathcal{G}$};
  \end{scope}
}
\node[font=\large] at (3.80,0.14) {$\cdots$};

\foreach \cx in {1.4,2.8,4.8} { \draw[tether] (6.18,-0.95) -- (\cx,-0.95); }

\foreach \cx/\rk in {1.4/{r_1}, 2.8/{r_2}, 4.8/{r_{|s|}}} {
  \draw[flow] (\cx,-0.42) -- (\cx,-0.68);
  \draw[tri] (\cx-0.42,-0.70) -- (\cx+0.42,-0.70) -- (\cx,-1.42) -- cycle;
  \node at (\cx,-0.90) {$r_\theta$};
  \draw[flow] (\cx,-1.42) -- (\cx,-1.74);
  \node[anchor=west, inner sep=1pt] at (\cx+0.04,-1.57) {$\rk$};
}
\node[font=\large] at (3.80,-1.25) {$\cdots$};

\node[side, fill=black!4] at (7.20,-0.95)
  {one network,\\ shared $\theta$,\\ $|s|$ evaluations};

\node[smx, minimum width=4.76cm, minimum height=0.58cm, inner sep=1pt]
  at (3.05,-2.05)
  {softmax: $\pi_\theta(\augsigma_i \mid s) \propto \exp\!\big(\beta(s)\, r_i\big)$};

\node[side, fill=black!4, text width=2.62cm] at (6.90,-2.05)
  {$\beta(s) = \log(|s|-1)$\\[1pt] $+\,\mathrm{softplus}(\tilde{c}_\epsilon)$};

\draw[tap] (5.55,0.30) -- (8.38,0.30) -- (8.38,-2.05) -- (8.27,-2.05);
\node[fill=white, inner sep=1pt] at (6.90,0.30) {$|s|$};

\draw[axis, -{Latex[length=1.1mm,width=1mm]}] (0.65,-3.90) -- (0.65,-2.46);
\draw[axis] (0.65,-3.90) -- (5.55,-3.90);
\foreach \ty/\tl in {-3.90/{0}, -2.54/{1}} {
  \draw[axis] (0.65,\ty) -- (0.57,\ty);
  \node[anchor=east, inner sep=1pt] at (0.57,\ty) {\tl};
}
\node[rotate=90, inner sep=1pt] at (0.30,-3.22) {$\pi_\theta(\cdot \mid s)$};

\foreach \cx/\h/\st/\p in {1.4/0.24/bar/{0.18}, 2.8/0.84/barwin/{0.62},
                           4.8/0.19/bar/{0.14}} {
  \draw[flow] (\cx,-2.34) -- (\cx,-3.96+\h);
  \draw[\st] (\cx-0.22,-3.90) rectangle (\cx+0.22,-3.90+\h);
  \node[anchor=west, inner sep=1pt] at (\cx+0.26,-3.80+\h) {\p};
}
\node[font=\large] at (3.80,-3.70) {$\cdots$};
\node[anchor=north, inner sep=2pt] at (2.80,-3.97)
  {$a_t$: expand $\augsigma_2$};

\end{tikzpicture}
\caption{Policy architecture. Each frontier state (oval: search state,
instance encoding) is ranked by the \emph{same} network $r_\theta$; a softmax
with the inverse temperature $\beta(s)$ of Eq.~\eqref{eq:practical_beta} maps the ranks
to the action distribution (illustrative values). Its greedy action is
$\argmax_i r_i$: $r_\theta$ is a GBFS queue key.}
\label{fig:architecture}
\end{figure}

\myparagraph{Network architecture}
A feed-forward network with parameters
$\theta$ maps each augmented state to a scalar rank
$r_\theta(\augsigma) \in \mathbb{R}$, using the fixed-size vectorization of
$\tuple{\sigma,\problem}$ borrowed from previous work \cite{aaai21,brugnara_ecai_2025}
(the search state together with an encoding of the objects and the goal) and also the same network architecture (to allow for a fair comparison).
The inverse temperature contributes one further learnable scalar $\tilde{c}_\epsilon$, unconstrained, which enters \eqref{eq:beta} through
$\log c_\epsilon \eqbydef \mathrm{softplus}(\tilde{c}_\epsilon)$. Since the softplus is
positive, this keeps $\beta(s) > 0$ and confines $c_\epsilon > 1$, i.e.
$\epsilon < 1/2$, which is exactly the regime covered by
Theorem~\ref{thm:sharp} and the only one of interest.
We fix $\Delta = 1$: since $c_\epsilon$ is unbounded, the policy can still be made
arbitrarily sharp, obtaining
\begin{equation} \label{eq:practical_beta}
  \beta(s) = \log\!\big(\max(|s| - 1,\, 1)\big) + \mathrm{softplus}(\tilde{c}_\epsilon).
\end{equation}
We initialize $\tilde{c}_\epsilon = 0$, i.e.
$c_\epsilon = 2$ and hence $\epsilon = 1/3$, and let training sharpen the policy
from there.
Figure~\ref{fig:architecture} summarizes the resulting architecture.

\myparagraph{Training algorithm}
We train the policy with plain on-policy
REINFORCE, updating the parameters after every episode. An episode is a rollout of
Eq.~\eqref{eq:policy}: starting from a sampled initial frontier, at each step
we sample a state to expand, apply the deterministic transition, and collect
the reward. Because the MDP need not terminate, we truncate episodes after a
budget of $N$ expansions; the return-to-go of a truncated episode is completed
with a constant terminal estimate of zero.\footnote{We
additionally grant a negligible reward ``crumb'' the first time each goal
conjunct is satisfied within an episode; this densifies the otherwise sparse
reward and is orthogonal to the formulation above. The same trick as in \citet{brugnara_ecai_2025}.} Notably, the algorithm
uses no symbolic heuristic: exploration is driven entirely by the stochastic
softmax policy and the entropy term below, rather than by an $\varepsilon$-greedy
schedule or a heuristic-biased behavior policy as in prior work.

Let $\tau = (s_0, a_0, \ldots, s_{L})$ be a (possibly truncated) episode of
length $L$, and let $G_t = \sum_{k=t}^{L-1} \gamma^{\,k-t} R_{k+1}$ be its
return-to-go from step $t$ (with the constant terminal estimate added when
truncated). Both the ranking weights $\theta$ and the inverse-temperature parameter
$\tilde{c}_\epsilon$ are trained, so we collect them in
$\phi \eqbydef (\theta, \tilde{c}_\epsilon)$ and ascend the entropy-regularized
objective whose per-episode gradient estimator is
\begin{equation} \label{eq:reinforce}
  g(\tau) \eqbydef \frac{1}{L} \sum_{t=0}^{L-1}
    \big[ \nabla_\phi \log \pi_\theta(a_t \mid s_t)\, G_t
        + \lambda\, \nabla_\phi \widehat{H}\big(\pi_\theta(\cdot \mid s_t)\big) \big],
\end{equation}
where $\widehat{H}(\pi_\theta(\cdot \mid s)) \eqbydef
H(\pi_\theta(\cdot \mid s)) / \log|s|$ is the Shannon entropy of the policy
normalized by the frontier size (and $0$ if $|s| = 1$) and $\lambda \geq 0$ is a constant coefficient.
The entropy bonus keeps the policy stochastic during training, counteracting the
sharpening effect of the learnable inverse temperature and thus preventing premature
convergence to a suboptimal ranking. Since both terms depend on
$\tilde{c}_\epsilon$ through $\beta$, the inverse temperature is shaped by the return and
by the entropy bonus alike. The parameters are updated after each episode $\tau$
by the gradient ascent steps
\begin{equation} \label{eq:updates}
  \theta \gets \theta + \alpha\, g_\theta(\tau),
  \qquad
  \tilde{c}_\epsilon \gets \tilde{c}_\epsilon + \alpha_c\, g_{\tilde{c}_\epsilon}(\tau),
\end{equation}
where $g_\theta$ and $g_{\tilde{c}_\epsilon}$ are the corresponding blocks of
$g(\tau)$. The two learning rates are kept distinct because the single scalar
$\tilde{c}_\epsilon$ tolerates, and needs, much larger steps than the network
weights; in practice, we realize \eqref{eq:updates} with Adam.
Algorithm~\ref{alg:reinforce} summarizes the procedure.

\begin{algorithm}[tb]
\caption{REINFORCE for search-state ranking}
\label{alg:reinforce}
\begin{algorithmic}[1]
  \REQUIRE training set $\trainingset$, horizon $N$, learning rates $\alpha$, $\alpha_c$, entropy weight $\lambda$
  \ENSURE ranking function $r_\theta$
  \STATE initialize $\theta$; \ $\tilde{c}_\epsilon \gets 0$
  \WHILE{training not stopped}
    \STATE sample $s_0 \sim \rho$; \ $t \gets 0$
    \WHILE{$s_t \neq \terminal$ \textbf{and} $t < N$}
      \STATE sample $a_t \sim \pi_\theta(\cdot \mid s_t)$ \COMMENT{Eq.~\eqref{eq:policy}}
      \STATE $s_{t+1} \gets T(s_t, a_t)$; \ $t \gets t+1$
    \ENDWHILE
    \STATE $L \gets t$; \ compute returns $G_t$ (constant terminal estimate if truncated)
    \STATE $g \gets \frac{\sum_{t} \big[\nabla_\phi \log \pi_\theta(a_t \mid s_t) G_t + \lambda \nabla_\phi \widehat{H}(\pi_\theta(\cdot \mid s_t))\big]}{L}$
    \STATE $\theta \gets \theta + \alpha\, g_\theta$
    \STATE $\tilde{c}_\epsilon \gets \tilde{c}_\epsilon + \alpha_c\, g_{\tilde{c}_\epsilon}$ \COMMENT{Eq.~\eqref{eq:practical_beta}}
  \ENDWHILE
  \RETURN $r_\theta$
\end{algorithmic}
\end{algorithm}
A practical strength of this scheme is that it is \emph{anytime}:
since we learn the policy rather than a value function tied to a fixed
exploration schedule, training can be stopped at any point and the current
$r_\theta$ used as guidance.

\myparagraph{Planning}
The planning dynamics closely follows the training dynamics. The planning algorithm is GBFS with a queue ordered by decreasing trained ranking $r_\theta$, which is completely equivalent to running the policy greedily. Note, however, that planning has a much
larger budget than training: its time limit allows for far more than the $N$
expansions of a training episode.

\myparagraph{Computational efficiency}
Because an RL state is an entire frontier, a naive implementation would score
every state in $s_t$ at every step, at a cost of $\sum_{t<L} |s_t|$ network
evaluations per episode; since each expansion replaces one state by at most $b$
successors, $|s_t| \leq 1 + t(b-1)$ and this cost is $O(L^2 b)$, quadratic in
the very horizon we want to keep large. Two implementation choices bring it down
to $O(Lb)$, one evaluation per generated state, in the forward and in
the backward direction alike.

First, ranks are cached during the episode simulation: since $\theta$ is fixed
within an episode, the ranks of the frontier states that survive a transition are
unchanged. At each step, we run a single batched forward pass on the newly generated
successors only, and the rollout is entirely gradient-free.

Second, the gradient is computed in a single batch per episode: an episode stores
each planning state it generates once, in a pool, and each frontier as a list of
indices into it. At update time we recompute the ranks of the whole pool in one
forward pass, so that a state belonging to several frontiers is scored only once,
and gather the per-step frontiers into an $L \times \max_t |s_t|$ matrix, padding
shorter frontiers with $-\infty$ entries, which receive zero probability. All $L$ policy distributions, the log-probabilities of the sampled
actions and the entropies thus come from a single vectorized row-wise softmax. Rebuilding the computational graph
at update time, rather than retaining it during the rollout, lets the backward
pass run on a single large batch instead of $L$ small ones.

As in the episode simulation, ranks are cached at planning time: the rank
of a state is computed once, in a single network call batched over the successors
of an expansion, and stored with the state in the open list. Guiding GBFS with
$r_\theta$ therefore costs one network call per expansion and scores each
generated state exactly once, the same accounting as any other heuristic, and
the frontier-level view of the MDP disappears entirely at planning time.

\section{Experiments}
\label{sec:experiments}

\begin{table*}[t]
\centering
\begin{tabular}{lrrrrrrrr}
\toprule
 & & & \multicolumn{3}{c}{Baseline} & \multicolumn{2}{c}{Our approach} & \\
\cmidrule(lr){4-6} \cmidrule(lr){7-8}
Domain & \#Inst. & Blind (\%) & Ep. & Time (minutes) & Cov. (\%) & Time (minutes) & Cov. (\%) & $\Delta t$ (minutes) \\
\midrule
\majsp       & 120 & 56\%  & 50000  & 927  & 85\% & 320 & 91\%  & 607 (65\%) \\
\kitting     & 40  & 18\%   & 100000 & 2560 & 76\% & 700 & 100\% & 1860 (73\%) \\
\replenish   & 655 & 8\%  & 25000  & 1158 & 95\% & 724 & 98\%  & 434 (37\%) \\
\bottomrule
\end{tabular}
\caption{\label{tab:results} Comparison against the baseline
\cite{brugnara_ecai_2025}. Training times are summed over the 10 runs (5 folds,
2 seeds) and coverages are averaged over them; Blind is the coverage of the
planner guided by $h=0$; $\Delta t$ is the baseline training time minus ours, in
minutes and, in parentheses, as a percentage of it.}
\end{table*}

\myparagraph{Benchmark domains}
We evaluate our approach on two temporally expressive
\cite{cushing_temporally_expressive} domains used by
\citet{brugnara_ecai_2025}, \majsp and \kitting, plus a new domain called \replenish.
\majsp is a job-shop scheduling problem in which a fleet of moving agents
transports items and products between operating machines; we use a variant in
which each agent is equipped with a non-rechargeable battery that is consumed
by movement, with an initial charge barely sufficient to treat all pallets, so
that plans must avoid unnecessary movements (1 robot, up to 3 pallets and 3
treatments, 6 positions).
In \kitting, some robots have to collect several components distributed in
different locations of a warehouse in order to compose a kit and then deliver it
to a specific location, synchronizing with a human operator (3 component types,
kits of up to 3 components, one kit to deliver, 1 robot); we remove a precondition of an
action from the domain (specifically, a robot can load a kit component even if
it is not the correct one in the target kit) in order to make the domain more
challenging for the planner.
Our \majsp and \kitting configurations are smaller than the ones used by
\citet{brugnara_ecai_2025}, because the battery and the removed loading
precondition make the instances considerably harder, so smaller configurations
already stress both learners.
\replenish models a packaging station: a set of drawers, each holding cardboard
of a single type with a bounded capacity, is used to build boxes in a prescribed
order. Building a box takes a type-dependent amount of time and consumes one
unit of cardboard of the requested type from a drawer of that type. A drawer can
be replenished with the type it already holds, or it can be re-typed, but only
after it has been completely emptied, which is strictly more expensive. Since
only one box can be assembled at a time while several drawers can be replenished
concurrently, the planner must decide when to interrupt production to prepare
the drawers for the boxes still to come. Instances vary in the number of
cardboard types (up to 5), of drawers (up to 4) and the length of the requested
sequence of boxes (from 5 to 8). We use 120 instances of \majsp, 40 of
\kitting and 655 of \replenish; all the domains feature dead ends.

\myparagraph{Experimental Setup}
We implemented the learning part of our framework in Python3 using PyTorch, and
the rollout simulator in Rust. Both approaches simulate their episodes on the
same Rust implementation of the temporal search, so the training times compare
the learning formulations only. As a planner, we use the same re-implementation of \tamer
\cite{tamer} used by \citet{brugnara_ecai_2025}, so that the two approaches
differ only in the learning formulation and in the way the learned network
informs the search: ours is the queue key of a GBFS, theirs is the heuristic
term of a weighted $A^*$.
We used the following hyperparameters: learning rate for the neural network
weights $\alpha = 0.0001$, learning rate for the $\tilde{c}_\epsilon$ parameter
$\alpha_c = 0.1$, maximum episode depth $N = 500$, entropy
weight $\lambda = 0.0001$, discount rate of the MDP $\gamma = 0.9$. For the
baseline of \citet{brugnara_ecai_2025} we use the same hyperparameters used by
them (maximum episode depth 100 for \replenish).

All the experiments in this section are run \emph{blind}, that is, no symbolic
heuristic is available to either approach, neither during learning nor during
search: otherwise, a coverage gap could be credited to $h_{\mathit{ff}}$ rather
than to the learning formulation under test, which is what this paper claims to
improve. Moreover, the three components of \citet{brugnara_ecai_2025} that consume
a heuristic (residual learning, bootstrapping at truncation and the multi-queue
search) are agnostic to how the learned function is obtained
and can apply to our ranking function.
Consequently, the only eligible baseline is the configuration of
\citet{brugnara_ecai_2025} that does not consume a symbolic heuristic in any of
its components: bootstrapping at episode truncation with a constant value,
learning from scratch rather than a residual, planning with a single queue
running weighted $A^*$ ($w=0.8$) on the learned value function alone, and
selecting the explorative action for off-policy learning uniformly at random.
This setting is mostly equivalent to the one of \citet{aaai21}, except that the counting
reward is used instead of the binary one, as it was shown to perform better in
general.
As a further reference point, we also report the coverage of the same planner
with no guidance at all ($h=0$), measuring how much of each benchmark is within
reach of blind search.

For each domain we perform a 5-fold cross validation, using each fold in turn as
test set for planning and the remaining 4 as training set for learning, and we
repeat the learning process with 2 random seeds, resulting in 10 runs per
approach and per domain; every run of our approach is compared against the run of
the baseline sharing the same fold and seed. The \emph{coverage} of a learned
network is the fraction of instances of its test fold that the planner solves
within the resource limits given below.
For the baseline, we trained with a fixed number of episodes (as required by the
fixed exploration rate schedule), namely the smallest multiple of 25K that attains a mean
coverage over the 10 runs of at least 80\%; in \kitting no budget we ran reaches
80\%, and we report the largest one. For our approach, we dump the network every
minute of training, and for each of the 10 runs we identify the earliest dump
whose coverage exceeds the coverage of the corresponding baseline run. For both
we report the total training time over the 10 runs and the mean coverage.

Training ran on AMD EPYC 7413 (2.65 GHz) and planning on AMD EPYC 9634 (2.25
GHz) processors; each planning run was allocated 20 GB of memory and a 600
seconds wall-clock limit. All the experimental data, benchmarks and code are
available in the additional material~\cite{AdditionalMaterial}, in the same
repository as \citet{brugnara_ecai_2025}.

\myparagraph{Results}
Table~\ref{tab:results} reports the outcome of the comparison. In all three
domains our approach reaches and exceeds the final coverage of the
baseline in a fraction of its training time, and it does so in every fold and
for every seed. The advantage is largest in \kitting, where we save 73\% of the
baseline training time while raising coverage from 76\% to 100\%.
This is consistent with the design of our MDP: because a single episode reasons
about an entire search queue rather than a single trajectory, it extracts
substantially more information about the search behavior of the resulting
guidance, which compensates for its higher cost per episode.
The Blind column shows that little of this coverage comes from the benchmarks
being easy: without any guidance the planner solves at most 56\% of the
test instances.

The ablation of \citet{brugnara_ecai_2025} shows that their formulation relies on
a symbolic heuristic to attain its best performance (bootstrapping, residual or second queue). Our formulation surpasses their blind configuration without any symbolic
information at all; whether it would benefit from such information to the same
extent is left open.

\section{Conclusion}

We presented a novel MDP formulation for learning domain-specific guidance for
temporal planning, which directly simulates a queue-based search: a state is
the search frontier and an action is the choice of the next state to expand. We
proved that its optimal policy expands states in the order induced by the
optimal distance heuristic, and that our policy class can realize any such
ranking; the policy is parametrized so that a ranking function can be extracted
and used in a standard GBFS schema, at one network evaluation per generated
state. By aligning learning and search, our approach learns quicker and guides
better than value-function-based schemata when no symbolic heuristic is
available.

As future work, we plan to integrate symbolic heuristics as in
\cite{brugnara_ecai_2025}, to investigate richer policy parametrizations, to
apply more advanced RL algorithms such as PPO, and to lift the encoding to the
graph search of classical and numeric planning, which requires modeling a closed
set.

\section*{Acknowledgments}
This work has been supported by the STEP-RL project funded by the European Research Council under GA n. 101115870.
This work has been carried out while Irene Brugnara was enrolled in the Italian National Doctorate on Artificial Intelligence run by Sapienza University of Rome in collaboration with Fondazione Bruno Kessler.

\bibliography{refs}

\end{document}